\documentclass{article}
\PassOptionsToPackage{numbers,sort&compress}{natbib}
\usepackage[preprint]{neurips_2026}
\usepackage[utf8]{inputenc}
\usepackage[T1]{fontenc}
\usepackage{url}
\usepackage{booktabs}
\usepackage{amsfonts,amsmath,amssymb}
\usepackage{nicefrac}
\usepackage{microtype}
\usepackage{xcolor}
\usepackage{tikz}
\usepackage{graphicx}
\usepackage{subcaption}
\usetikzlibrary{positioning,arrows.meta}
\usepackage{enumitem}
\usepackage{hyperref}
\usepackage[capitalise]{cleveref}
\setlist{nosep,leftmargin=1.2em}
\makeatletter
\renewcommand{\@noticestring}{NeurIPS 2026 Fusion Equilibrium Challenge: Competition Methodology Report.}
\makeatother
\newcommand{\psin}{\psi_{\mathrm n}}

\title{Learned Euler–Lagrange Equilibria Across Tokamaks}

\author{%
  Lyra Zhornyak \\
  University of Pennsylvania \\
  \texttt{zhornyak@seas.upenn.edu} \And
  M. Ani Hsieh \\
  University of Pennsylvania \\
  \texttt{mya@seas.upenn.edu}}

\begin{document}
\maketitle

\section{Introduction}
A tokamak is a machine that confines hot plasma in a torus with magnetic fields generated both by external coils and the plasma itself.
In standard operating regimes, plasma evolves slowly and the quasi-static equilibrium of the plasma can be described as the solution of the Grad--Shafranov (GS) equation for the poloidal flux \(\psi(R,Z)\) on the radial \(R\) and vertical \(Z\) axes,
\begin{gather}
\Delta^*\psi\equiv R\,\partial_R\!\big(R^{-1}\partial_R\psi\big)+\partial_Z^2\psi=-\mu_0Rj_\phi\label{eq:gs},\\
j_\phi=R\,p'(\psi)+FF'(\psi)/(\mu_0R). \label{eq:curr_density}
\end{gather}
The level-sets of \(\psi\) form nested toroidal flux surfaces, whose shape depends on the toroidal current density \(j_\phi\) and on which both the plasma pressure \(p\) and toroidal field function \(F=R B_\phi\) are constant.
Thus, \(j_\phi\) is determined by the two terms in \cref{eq:curr_density}, \(p'\) and \(FF'\), whose balance shifts as the current density diffuses resistively over time, carrying a history of the plasma current and heating.

Challenge 2 of the NeurIPS 2026 Fusion Equilibrium Challenge~\cite{challenge2026} asks if a model trained on one tokamak (DIII-D) can produce accurate predictions of the poloidal flux \(\psi\) for another tokamak (MAST) when magnetic sensor information is not available.
Only the coil currents, net plasma current, and two Thomson-scattering profiles of electron temperature and density are provided.
DIII-D and MAST represent tokamaks of two different classes (conventional and spherical) with large differences in size, coil configuration, and shape (an aspect ratio of $2.5$ versus $1.3$~\cite{luxon2003anomalies,sykes2001}).
Direct correlations between the inputs and flux maps are under-determined and, as the equilibrium depends on the geometry, machine specific.
For this reason, most existing learned equilibrium reconstructions have focused only on one machine and have used magnetic sensors as additional inputs (e.g.~\cite{joung2020,wai2022}).
Learning a reconstruction that transfers requires careful separation of the shared plasma physics and the boundary conditions imposed by the geometry and configuration of each machine.

To facilitate transfer, Euler--Lagrange Minimization (ELM)~\cite{zhornyak2026elm} proposes learning a local material primitive, the Lagrangian density.
By restriction to a local space-time patch, a stationary action translates into a collocation of residuals against the Euler--Lagrange (EL) equations.
This formulation of the system dynamics decouples the model error from the integration error, produces stable rollouts over long time horizons, and lets a model trained on one domain operate in an entirely different boundary configuration without retraining.
The same principle, learn local physics and leave geometry to the solver, has also seen success in broader contexts~\cite{ma2023nclaw,shaffer2026meec,parish2016fiml}.
This entry builds on this perspective by formulating flux surface reconstruction as two coupled EL problems, the equilibrium and the diffusion of its current, and by using machine-normalized quantities where appropriate.

\section{Methodology}\label{sec:methods}
The equilibrium described by \cref{eq:gs} is the stationary point of an energy functional, representing the balance of the field energy and the work done by a given toroidal current density \(j_\phi\).
To validate the form of this functional, two networks are trained to capture the positional dependence of these quantities, assuming a local energy functional, $W[\psi]$, to be quadratic in \(\nabla\psi\) and a current density, $j_\phi$, to be a position-weighted sum of free functions of \(\psi\).
As MAST operates on a different range of \(R\) than DIII-D, these networks are distilled into the following reduced order models
\begin{equation}
W[\psi]=\int\big(\alpha_1R^{\alpha_2}|\nabla\psi|^2-j_\phi\psi\big)\,dR\,dZ,\qquad j_\phi=R^{\beta_1}f_1(\psi)+R^{\beta_2}f_2(\psi).
\label{eq:law}
\end{equation}
The above models are found to explain 99.9\% of the observed variation of the networks, with constants essentially equal to the GS values \(\alpha_1=\frac{1}{2\mu_0}\), \(\alpha_2=-1\), \(\beta_1=1\), and \(\beta_2=-1\).
Beyond confirming that the flux maps are standard EFIT~\cite{lao1985} reconstructions with no additional terms, we also provide evidence that the energy functional the ELM solve is built from can be identified from data.
This raises a broader point on what this transfer challenge asks: not a challenge of physics identification beyond GS (such as toroidal flow or pressure anisotropy), but of identifying profiles and inputs, particularly of \(j_\phi\).

\begin{figure}[b]
\centering
\begin{tikzpicture}[font=\footnotesize, node distance=5mm and 3.5mm,
  bx/.style={draw, rounded corners=2pt, align=center, minimum height=11mm, text width=29.5mm, inner sep=1pt},
  lrn/.style={bx, fill=orange!18},
  arr/.style={-{Stealth[length=1.8mm]}, semithick}]
\node[bx] (in) {\textbf{Inputs and Geometry}\\ currents, Thomson};
\node[bx, right=of in] (rt) {\textbf{1 Radial Target}\\ Thomson centroid};
\node[lrn, right=of rt] (df) {\textbf{4 Current Evolution}\\ learned dissipation};
\node[lrn, right=of df] (mp) {\textbf{5 Final Solve}\\ learned density};
\node[lrn, below=of in] (law) {\textbf{0 Energy Functional}\\ fitted GS form};
\node[lrn, below=of rt] (hd) {\textbf{2 Current Profile}\\ initial \(p'\), \(FF'\)};
\node[bx, below=of df] (vz) {\textbf{3 Vertical Target}\\ zero vertical force};
\node[bx, below=of mp] (ro) {\textbf{6 Read-out}\\ \(q_{95}\), \(\beta_N\)};
\draw[arr] (in)--(rt); \draw[arr] (rt)--(hd); \draw[arr] (hd)--(vz); \draw[arr] (vz)--(df); \draw[arr] (df)--(mp); \draw[arr] (mp)--(ro);
\draw[arr, dashed] (law)--(hd);
\end{tikzpicture}
\caption{Pipeline of the computation order. Each rectangle represents a stage and shaded stages contain a part learned from DIII-D. Stages 2, 3 and 5 solve the EL equation of stage 0 (dashed).}
\label{fig:pipe}
\end{figure}
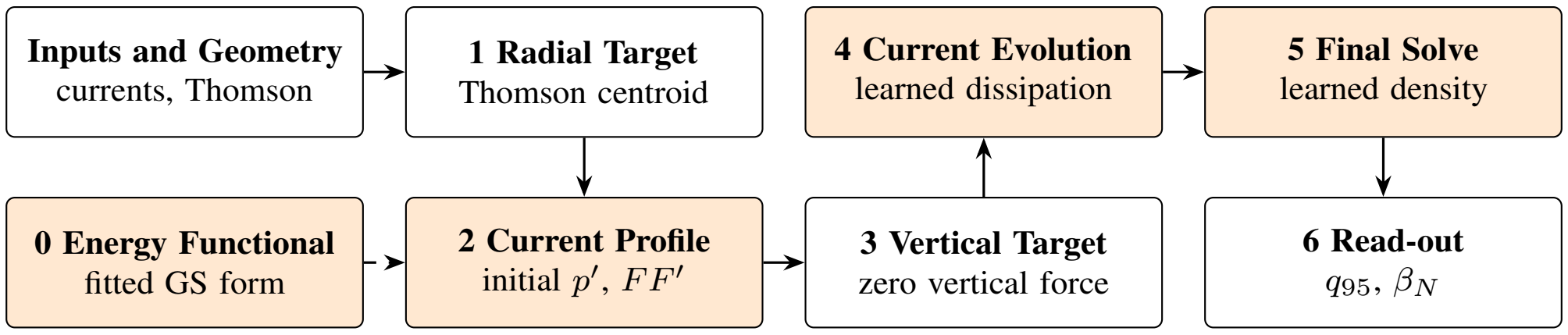

With this in mind, this method can be understood as a staged process to produce increasingly accurate estimates of \(p'\) and \(FF'\), outlined in \cref{fig:pipe}.
The two primary learned components both target \(j_\phi\): a network mapping machine-normalized quantities to an initial estimate of the current density profile, and a correction to the plasma resistivity that describes how the current diffuses.
We now proceed stage by stage through the method in \cref{fig:pipe}.

\paragraph{1, 3. Radial and Vertical Targets.}
From the current profile \(j_\phi\), we can conduct a free boundary solve of the poloidal flux \(\psi\).
For each frame, an Anderson-accelerated Picard~\cite{walker2011} iteration, indexed by \(n\), solves \cref{eq:law} for \(\psi^{(n+1)}\) given \(j_\phi^{(n)}\), with the coils' vacuum flux precomputed and superposed, and the solve boundary set by the plasma current's free-space response, computed from the same energy.
The peak and last closed flux surface of \(\psi^{(n+1)}\) are then used to calculate \(j_\phi^{(n+1)}\).
Unfortunately, the position of the plasma peak is not stable without the additional information provided by magnetic sensors, especially in the vertical direction.
To stabilize the solve, we add a pinning field \(\psi_{\mathrm{pin}}\) at each iteration that adds a fictitious force to move the peak of the flux to a pin location \((R_{\mathrm{pin}}, Z_{\mathrm{pin}})\):
\begin{equation}
    \psi_{\mathrm{pin}}=\gamma_1 R^2+\gamma_2R^2Z, \qquad \gamma_1 = -\frac{1}{2R_{\mathrm{pin}}}\left(\frac{\partial\psi}{\partial R} + 2\gamma_2 R_\mathrm{pin}Z_\mathrm{pin}\right), \qquad \gamma_2 = -\frac{1}{R_{\mathrm{pin}}^2} \frac{\partial\psi}{\partial Z}. \label{eq:pin}
\end{equation}
In stage~1, \(R_{\mathrm{pin}}\) is set directly on each frame of a shot as the pressure-weighted centroid of the Thomson electron pressure. As the Thomson system is radial on MAST, \(Z_{\mathrm{pin}}\) is temporarily set to 0 to facilitate the initial solve.
In stage~3, candidate values for \(Z_{\mathrm{pin}}\), evenly spaced within \(\pm0.21\)\,m~\cite{meyer2011} at that machine's grid resolution, are trialled across every fourth frame above 60\% of peak \(I_p\).
The resulting squared restoring force \(\gamma_2\) summed across these frames is then minimized to find the interpolated optimum \(Z_\mathrm{pin}\), once per shot.

\begin{figure}[t]
\centering
\includegraphics[width=0.48\linewidth]{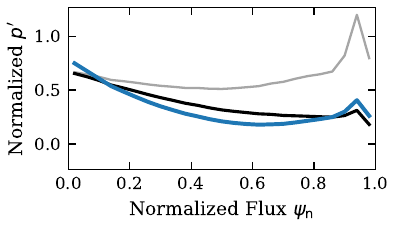}\hfill
\includegraphics[width=0.48\linewidth]{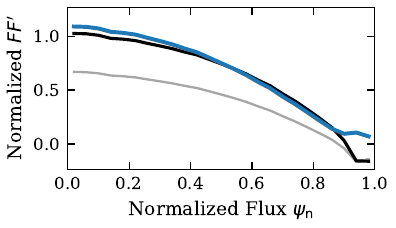}
\caption{Normalized current profile on a held-out DIII-D frame: $p'$ (left) and $FF'$ (right), for the EFIT target (black), the model's prediction (blue), and the DIII-D average (grey).}
\label{fig:head}
\end{figure}

\paragraph{2. Current Profile.}
For the initial solve, we assume that the current profile matches the DIII-D average profile, providing a coarse estimate of the shape of the flux map.
From this map and the inputs, we calculate the dimensionless quantities in \cref{tab:head} and a multilayer perceptron (MLP) is trained with additive noise of the measured pre-pass error to predict the true current profile (\cref{fig:head}).

\paragraph{4. Current Evolution.}
A current's radial distribution also depends on its history, being induced at the plasma edge and gradually diffusing towards the center.
We model this via the charge \(Q(\rho,t)\) that has flowed around the torus inside the flux surface at radius \(\rho\) normalized to the LCFS, so that \(\partial_tQ\) is the enclosed current, evolving as the EL equation for the flux-surface-averaged Ohm’s law~\cite{hinton1976,felici2011}:
\begin{equation}
\frac{\partial}{\partial t}\left(\ell\,\partial_tQ\right)=\frac{\partial}{\partial\rho}\left[\frac{\lambda}{\lambda_0\,g}\left(\partial_\rho\partial_tQ-\frac{V_\rho}{2\pi}\frac{\langle j_{bs}B\rangle}{F}\right)\right].
\label{eq:diff}
\end{equation}
\begin{table}[t]
\centering
\caption{Dimensionless quantities used as inputs, measured on the initial solve. $R_0$, $a$, $\kappa$, $\delta$ and the
poloidal length $L_{\rm pol}$ are calculated on the $\psin=0.995$ contour; $\langle\cdot\rangle$ are volume averages of Thomson data on its flux surfaces; $F$ is from the TF current~\cite{luxon2003anomalies}. $q_{\rm cyl}$, $\beta_{p,e}$ and $f_{\rm GW}$ enter as $\log_{10}$.}
\label{tab:head}
\footnotesize
\begin{tabular}{@{}lll@{}}
\toprule
Shafranov parameter & $\Lambda=\beta_p+l_i/2$ & from the coils' vertical field, $B_v=\frac{\mu_0I_p}{4\pi R_0}\big(\ln\frac{8R_0}{a\sqrt{\kappa}}-\frac32+\Lambda\big)$~\cite{shafranov1966}\\
Cylindrical safety factor & $q_{\rm cyl}$ & $\pi a^2(1+\kappa^2)F/(\mu_0R_0^2I_p)$\\
Electron poloidal beta & $\beta_{p,e}$ & $2\mu_0\langle en_eT_e\rangle/B_p^2$, $B_p=\mu_0I_p/L_{\rm pol}$\\
Greenwald fraction & $f_{\rm GW}$ & $\langle n_e\rangle/(I_p/\pi a^2)$ in $10^{20}$\,m$^{-3}$, MA, m~\cite{greenwald1988}\\
Discharge phase & $I_p/I_p^{\max}$ & plasma current over the shot's peak\\
Shape & $\kappa$, $\delta_u$, $\delta_l$ & elongation, upper and lower triangularity\\
\bottomrule
\end{tabular}
\end{table}%
\(\ell\) is the inductance and \(g\) the conductance per unit \(\rho\), calculated from the flux surfaces and, for \(g\), Sauter's neoclassical resistivity~\cite{sauter1999}.
\(\langle j_{bs}B\rangle\) is the pressure-driven bootstrap current~\cite{redl2021}, \(V_\rho\) is the volume per unit radius, \(F=RB_\phi\), and the measured \(I_p\) enters as boundary data.
A correction \(\lambda=\ln(1+\exp(\theta_0+\theta_1\rho+\theta_2\ln(T_e/T_{e0})+\theta_3\ln q))\), where \(T_e/T_{e0}\) is the normalized temperature and \(q\) is the safety factor, has constants \(\theta\) trained on DIII-D and is normalized by \(\lambda_0\), its \(g\)-weighted harmonic mean.
\Cref{eq:diff} is integrated across the entire shot to provide a radial distribution of \(I_p\).

\paragraph{5, 6. Final Solve and Read-out.}
Every frame now has a final solve from the estimated quantities above, refitting \(FF'\) on each iteration to keep the stage-4 enclosed current while \(p'\) keeps its stage-2 shape.
A second MLP trained on DIII-D then slightly redistributes current between flux surfaces from the profile and Thomson \(T_e\) and \(n_e\).
\(q_{95}\) and \(\beta_N\) are calculated from the predicted map, \(\beta_N\) from the Thomson electron pressure times a total-to-electron pressure ratio~\cite{akers2000}.
The submitted maps are averaged over 13 frames and \(q_{95}\) is shrunk 15\,\% towards the shot median to reduce jitter.

Our entry achieves a transfer ratio of \(G=0.9223\) and ties for second place in Challenge~2.
In addition to the data provided by the competition organizers, public machine geometry~\cite{freegs,omas,sykes2001} and the constants from literature described in the methods section are used in this method.
No pre-trained models or additional data were used.

\section{Discussion}\label{sec:disc}
The achieved transfer rests on keeping machine geometry out of learned components.
The underlying physics is the same, so by training using dimensionless inputs on a problem independent of geometry we can create learned components that remain valid in new tokamaks.
Care must be taken in the selection of the dimensionless units, however, so that the distribution of these quantities remains similar across the two machines.

One consequence of using EFIT to produce the data is that the GS equation holds exactly and there is no new physics to identify and transfer.
The challenge can be reduced to finding the current density profile and the position of the peak plasma flux, as was done here; when these quantities are exact, a solve reproduces the true flux field closely.
Even still, the two EL problems identified in this method (GS and current diffusion) are fundamentally linked.
Future work remains to identify if these two problems can be combined, thereby converting the multi-stage pipeline described in this report into a single coherent solution across the shot.

\clearpage
\paragraph{AI disclosure.} 
Development and analysis of code and experiments was facilitated with Anthropic's Claude models.
Clarity and soundness feedback were also used in the writing of this report.
No language model is used during training or prediction in this method.

{\small\bibliography{references}}
\end{document}